\documentclass[11pt,letterpaper]{article}
\usepackage[T1]{fontenc}
\usepackage[utf8]{inputenc}
\usepackage[margin=1in]{geometry}
\usepackage{amsmath,amssymb,amsfonts}
\usepackage{algorithmic}
\usepackage{graphicx}
\usepackage{textcomp}
\usepackage{xcolor}
\usepackage{tikz}
\usepackage{float}
\usepackage{pgfplots}
\pgfplotsset{compat=1.18}
\usepackage{cuted}

\usepackage{subcaption}

\def\BibTeX{{\rm B\kern-.05em{\sc i\kern-.025em b}\kern-.08em
    T\kern-.1667em\lower.7ex\hbox{E}\kern-.125emX}}

\usepackage{acronym}
\usepackage[belowskip=-10pt,aboveskip=1.8pt]{caption}
\usepackage{standalone}
\usepackage{url,enumitem, cite}
\usepackage{verbatim}
\usepackage[bookmarks,colorlinks]{hyperref}
\usepackage{soul}
\usepackage{mathrsfs}
\usepackage[ruled,linesnumbered,vlined]{algorithm2e}
\usepackage{dsfont}
\usepackage{booktabs}

\ifcsname lx@acronym\endcsname
  \def\ac#1{\csname paperAC#1\endcsname{}}
  \def\acp#1{\csname paperAC#1\endcsname{s}}
  \def\paperFirst#1#2#3{\gdef#1##1{#2##1 (#3##1)\gdef#1{#3}}}
  \def\acresetall{%
    \paperFirst\paperACimts{Irregular Multivariate Time Series}{IMTS}%
    \paperFirst\paperAClti{Linear Time-Invariant}{LTI}%
    \paperFirst\paperACtsfm{Time-Series Foundation Model}{TSFM}%
    \paperFirst\paperACzoh{zero-order hold}{ZOH}%
    \paperFirst\paperACmse{mean squared error}{MSE}%
    \paperFirst\paperACmae{mean absolute error}{MAE}%
    \paperFirst\paperACcrps{continuous ranked probability score}{CRPS}%
  }
  \acresetall
\fi

\SetKwInput{KwData}{\textbf{Init}}
\acrodef{imts}[IMTS]{Irregular Multivariate Time Series}
\acrodef{lti}[LTI]{Linear Time-Invariant}
\acrodef{tsfm}[TSFM]{Time-Series Foundation Model}
\acrodef{zoh}[ZOH]{zero-order hold}
\acrodef{mse}[MSE]{mean squared error}
\acrodef{mae}[MAE]{mean absolute error}
\acrodef{crps}[CRPS]{continuous ranked probability score}

\title{Causal Zero-Shot State Estimation for Irregular Multivariate Time Series}
\author{Omer Hazan, Zohar Sorek, Matan Pagi, Shahar Rapp and Hagai Ravid\\
Psistar AI}
\date{December 22, 2026}
\begin{document}
\maketitle

\begin{abstract}
\bfseries
Industrial sensor networks rarely produce synchronized, regularly
sampled data. Channels report at different rates, on events or with
delays, so at any moment only some sensors hold a current reading. Most
forecasting models, however, expect a fully observed
input on a regular grid. Mapping the readings onto a grid requires
choices that change what a downstream model sees, and interpolation
reads values that arrive later, which rules it out online. We propose to
treat causal state estimation as an explicit intermediate task: at every
event time, estimate the current value of every channel from the
readings available up to that time only. Our framework is a causal
estimator that embeds each reading by its value, summarizes each
channel's recent readings and lets the channels exchange information
through attention. Pre-trained once on a synthetic corpus of controlled
and autonomous dynamical systems, it is applied to real systems without
further training. To compare it with \acp{tsfm}, we recast state
estimation as a forecasting problem with covariates; our estimator
attains a lower \ac{mse} and \ac{crps} than these models on all four
public benchmark systems we evaluate, although they are orders of
magnitude larger. Filling the missing history of four \acp{tsfm} with our
causal estimates lowers their \ac{crps} in 14 of 16 model--system pairs
without retraining them, and a small read-out trained on the frozen
estimator forecasts more accurately than every zero-shot \ac{tsfm} on
three of the four systems.

\end{abstract}
\acresetall

\section{Introduction}

Time-series analysis supports a broad range of tasks, including forecasting, classification, anomaly detection, and soft sensing. These tasks arise in many real-world facilities, where networks of sensors continuously monitor equipment and operating conditions. By extracting useful information from these measurements, data-driven methods can improve routine monitoring and maintenance. For example, forecasts of expected system behavior can help identify emerging faults early enough to support investigation or intervention before their consequences become severe.

\begin{figure}[t]
\centering
\def\taskfig{figures/causeal_state_imts.png} % <-- path to the image
\IfFileExists{\taskfig}{%
  \includegraphics[width=\textwidth]{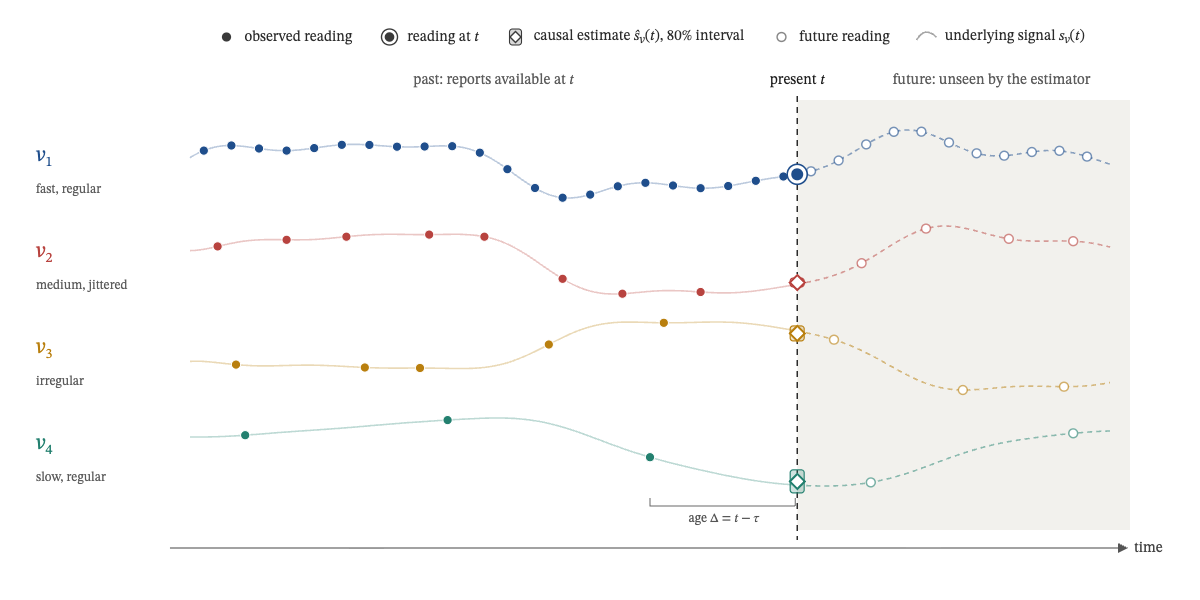}%
}{%
  \fbox{\parbox[c][5cm][c]{0.95\textwidth}{\centering Causal state estimation in an IMTS (image placeholder)}}%
}
\caption{Causal state estimation in an irregular multivariate time
series. Four channels report
at their own rates: $v_1$ fast and regularly, $v_2$ at a medium rate
with jitter, $v_3$ irregularly, and $v_4$ slowly. At the present time
$t$, the estimator sees only the reports available at $t$ (filled dots);
later readings (hollow circles) are unseen. Channel $v_1$ reports at $t$
and keeps its reading, and every other channel receives a causal
estimate $\hat s_v(t)$ (diamond) with its 80\% interval (box), made from
the reports of all channels up to $t$. The age $\Delta=t-\tau$ of a
channel's newest report shows how stale it is. Thin lines show the
underlying signals $s_v(t)$.}
\label{fig:task}
\end{figure}

In practice, however, sensor measurements are often not collected as synchronized, regularly sampled sequences. Instead, they form an \ac{imts}: different channels may be observed at different sampling rates, and the sampling rate of an individual channel may also vary over time. Consequently, a timestamp may contain an observation for only a subset of the monitored variables. This irregularity can reflect differences in sensor design, communication constraints, event-triggered measurement, or data loss. Most models for these tasks expect a fully observed input on a regular time grid, and an \ac{imts} does not supply one.

A common way to address this challenge is to map observations onto a regular time grid, for example by interpolation or aggregation. Yet this step requires choices about the target grid and the treatment of unobserved values. Those choices can affect the information presented to a downstream model, and a resampling procedure that uses measurements from later times may also be unsuitable for online applications, where predictions must be made using only information available at the time of prediction. These concerns are particularly relevant in operational settings, where new observations arrive continuously and the data available at any given moment may differ across sensors.

An alternative is to develop models specifically for \ac{imts} and provide them with the observed values together with their acquisition times. For example, ODE-RNNs and Latent ODEs model continuous-time dynamics between observations, while Multi-Time Attention Networks (mTANs) use learned time embeddings and attention to form representations from irregular observations \cite{rubanova2019latent,shukla2021multi}. Such approaches can avoid requiring a fully observed, regularly sampled input grid. However, dedicated \ac{imts} models address different objectives: mTANs are evaluated on interpolation and classification, whereas t-PatchGNN is designed for forecasting \cite{zhang2024irregular}. Thus, a model that directly consumes irregular observations does not necessarily provide an explicit estimate of the full sensor state at each observation time.

For forecasting the behavior of a physical system, it is useful to distinguish the system's current state from the dynamics that govern how that state evolves. When only a subset of sensors reports at a given time, the current full state is not directly observed. A forecasting model may learn to infer the missing state information implicitly from the available history; however, unless full-state estimation is part of its design, that estimate need not be explicitly available as a reusable representation for other tasks.

In this work, we propose a causal, zero-shot state estimation framework for
irregular multivariate time series. Our approach reconstructs a complete
multivariate state at each observation timestamp using only information
available up to that time, providing a task-agnostic representation of
asynchronous sensor measurements.

The main contributions of this paper are summarized as follows:

\begin{itemize}[leftmargin=*, itemsep=0.5em]

    \item \textbf{State estimation as an intermediate learning task.}
    We formulate irregular multivariate state estimation as an explicit intermediate
    task for handling \ac{imts}, separating the reconstruction of
    missing sensor values from downstream prediction objectives.
    This formulation enables a unified representation that can be
    reused across different time-series tasks and architectures.

    \item \textbf{Causal state estimation for online applications.}
    We develop a causal state estimation framework that estimates the
    complete multivariate state at each observation timestamp
    using only current and historical measurements, without
    relying on future observations. This enables its application
    in online and real-time settings.

    \item \textbf{Improving state-of-the-art models through state estimation.}
    We demonstrate that causal state estimation can improve the
    performance of state-of-the-art time-series models,
    highlighting the benefits of explicitly reconstructing
    multivariate states before downstream modeling.

    \item \textbf{Competitive forecasting with a lightweight read-out.}
    We show that combining our zero-shot state estimator
    with a lightweight, task-specific multilayer perceptron
    (MLP) can outperform \ac{imts} forecasters trained in full
    on most of the evaluated plants, demonstrating the effectiveness of
    explicit state reconstruction even when paired with
    a relatively simple prediction architecture.

    \item \textbf{Transferable representations from physical-system pre-training.}
    We show that pre-training on simulated controlled and autonomous dynamical systems,
    with causal sensor-state estimation as the only objective, yields
    a representation that transfers to real plants: frozen, it estimates
    withheld readings zero-shot, and a lightweight read-out trained on top
    of it can outperform \ac{imts} forecasters trained in full on the evaluated plants.

\end{itemize}

\section{Problem Formulation}

\paragraph{Underlying Physical System.}
In a feedback-controlled process, sensor measurements inform a controller that selects the actuation to influence the dynamics and track a reference. Following Brunton and Kutz~\cite{brunton2019linear}, let $\mathbf{w}_d(t)$ denote disturbances acting on the process dynamics (e.g., uncommanded changes in ambient temperature), and $\mathbf{w}_n(t)$ denote measurement noise (e.g., electronic noise). A general process and measurement model is
\begin{equation}
    \begin{aligned}
        \dot{\mathbf{x}}(t) &= f\big(\mathbf{x}(t),\mathbf{u}(t),\mathbf{w}_d(t)\big),\\
        \mathbf{y}(t) &= g\big(\mathbf{x}(t),\mathbf{u}(t),\mathbf{w}_n(t)\big)
    \end{aligned}
    \label{eq:dynamics}
\end{equation}
Here, $\mathbf{x}(t)\in\mathbb{R}^n$ is the process state, $\dot{\mathbf{x}}(t)$ is the derivative of $\mathbf{x}(t)$ in time, $\mathbf{u}(t)\in\mathbb{R}^m$ is the actuation, and $\mathbf{y}(t)$ is the measured output; $f$ and $g$ denote the dynamics of the process and the measurement map. We do not specify the controller law, and treat the realized actuation as an input to the process model.

The process is monitored by $V$ sensor channels, indexed by $\mathcal{V}=\{1,\dots,V\}$. We denote the full sensor state by the vector of channel values
\begin{equation}
    \mathbf{s}(t) = [s_1(t),\dots,s_V(t)]^\top, \qquad s_v(t)=h_v\big(\mathbf{x}(t),\mathbf{u}(t)\big), \quad v\in\mathcal{V}.
    \label{eq:channel_signal}
\end{equation}
A channel may measure one state coordinate, combine several states, measure an actuator, or report an input; different channels may provide redundant or overlapping measurements. The full vector is not necessarily observed at any one time: reports may be noisy, asynchronous, or delayed, as described below. We do not assume that $f$, $g$, or $h_v$ are known or that the channels determine $\mathbf{x}(t)$, although in many cases $\mathbf{u}(t)$ is known but not measured. Usually $\mathbf{u}(t)$ is set by the controller, and we have access to its corresponding setpoint.

\paragraph{Irregular Sensor Observations.}
In principle, operators may want to sample every sensor as often as possible. In practice, memory, computation, communication bandwidth, power, and other constraints limit how frequently measurements can be acquired, transmitted, or stored. Engineers therefore assign different sampling rates to different channels, or use event-triggered reporting: a sensor may be sampled periodically but write a new value only after it changes by more than a threshold. Communication losses and variable delays can add further gaps. These mechanisms produce irregular and asynchronous multivariate time series, even when some channels follow a fixed schedule.

Accordingly, channel $v$ reports at its own set of times $\mathcal{T}_v=\{\tau_{v,1}<\tau_{v,2}<\dots\}$. The times may be regularly spaced for one channel and irregular for another; timestamp jitter and event-triggered reporting are reflected in the reported measurement times $\tau_{v,i}$. A report is represented as
\begin{equation}
    r_{v,i} = \big(v,\;\tau_{v,i},\;\alpha_{v,i},\;y_{v,i}\big)
    \label{eq:record}
\end{equation}
where $y_{v,i}$ is the value reported by channel $v$ at measurement time $\tau_{v,i}$. The signal $s_v(t)$ in Eq.~\eqref{eq:channel_signal} is the underlying channel quantity of interest. Each report is associated with that quantity for the same channel and time, but we leave the measurement process relating them unspecified; in particular, we assume neither additive noise nor a specific noise distribution. The availability time $\alpha_{v,i}\ge\tau_{v,i}$ is when the report reaches the consumer. We use the reported measurement time in this formulation and do not estimate timestamp error separately. Input channels can also carry command knots logged before their effective time; these planned records are excluded from the estimator's evidence. The distinction between measurement and availability times matters because a delayed observation cannot be used before it arrives. The union $\mathcal{T}=\bigcup_v\mathcal{T}_v$ defines the event times of the \ac{imts}; typically, only a subset of channels reports at any event time. Our estimator's objective then is to estimate the current value of every channel from the readings available up to that time only.

\section{Proposed Causal State Estimation Framework}
\label{sec:method}

This section presents our framework for causal state estimation. At each
event time $t\in\mathcal{T}$, it takes the reports that have been both
measured and received by $t$, and estimates the full sensor state
$\mathbf{s}(t)$ of Eq.~\eqref{eq:channel_signal}, returning for every
channel a set of quantiles of its current value rather than a single
number. The framework is pre-trained once on a synthetic corpus of
controlled and autonomous dynamical systems (Section~\ref{sec:pretraining}) and is then
applied to new systems without further training.
Section~\ref{sec:overview} defines the representation that the framework
produces at each event time. Section~\ref{sec:tokenization} describes how
each report becomes a token.
Section~\ref{sec:architecture} presents the estimator, which encodes the
recent reports of each channel causally, lets the channels exchange
information, and outputs the quantiles, and Section~\ref{sec:objective}
gives the objective it is trained with.

\subsection{Framework Overview}
\label{sec:overview}

\begin{figure}[t]
\centering
\def\frameworkfig{figures/algorithm_overview.png}
\IfFileExists{\frameworkfig}{%
  \includegraphics[width=\textwidth]{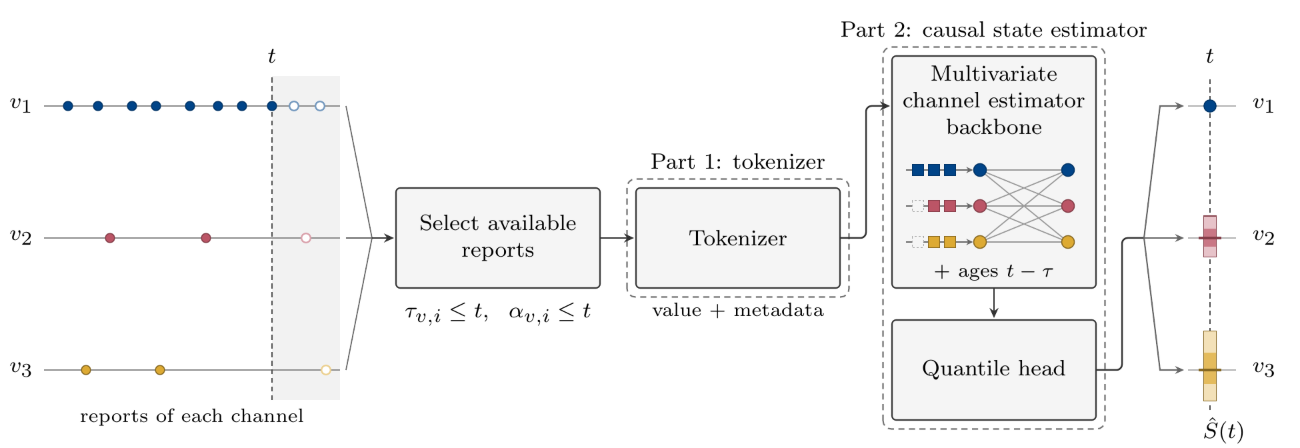}%
}{%
  \fbox{\parbox[c][5cm][c]{0.95\textwidth}{\centering Framework overview (image placeholder)}}%
}
\caption{Overview of the framework. At an event time $t$, only the
reports measured and received by $t$ are kept. Each report is embedded
by its value, and the causal state estimator
encodes each channel's recent reports, exchanges information across
channels and outputs quantiles of every channel's value at $t$. A
channel that reports at $t$ keeps its value; the others receive an
estimate whose spread shows its uncertainty.}
\label{fig:framework}
\end{figure}

Our framework turns an irregular stream of sensor reports into an
estimate of the full sensor state at every event time. It has two
learned parts, shown in Fig.~\ref{fig:framework}. The first is a
\emph{value embedding} (Section~\ref{sec:tokenization}), which encodes
each report on its own into a token, from its value read relative to its
channel's history. It holds no parameters tied to a particular channel,
so the same weights apply to any set of sensors, including those of
systems never seen in training. The second is a \emph{causal state estimator}
(Section~\ref{sec:architecture}). It reads the tokens of each channel's
recent reports together with how long ago each was measured, summarizes
each channel's recent history, lets the channels exchange information
through attention, and returns quantiles of every channel's current
value. Before either part runs, a selection step keeps only the reports
available at the estimation time $t$, those with $\tau_{v,i}\le t$ and
$\alpha_{v,i}\le t$, so that no later report can influence the estimate.

\paragraph{Target Event-Time Representation.}
At each event time $t\in\mathcal{T}$, the framework outputs for every
channel $v$ a vector of $K$ quantiles of its value $s_v(t)$,
\begin{equation}
\hat{\mathbf{q}}_v(t)=\bigl[\hat q_v(t;p_1),\dots,\hat q_v(t;p_K)\bigr],
\qquad p_k=\frac{k}{K+1},
\label{eq:target-rep}
\end{equation}
with $K=21$ in our experiments. A channel that reports at $t$ keeps its reported value in every quantile, so observed values are retained
exactly and excluded from the loss and metrics, while every other channel receives an estimate. Stacking the channels gives the estimated state $\hat{\mathbf{S}}(t)\in\mathbb{R}^{V\times K}$, whose median column is a point estimate of $\mathbf{s}(t)$ and whose spread expresses the uncertainty of each estimate. Because $\hat{\mathbf{S}}(t)$ depends only on reports available at $t$, it can be computed online as new reports arrive. Algorithm~\ref{alg:framework} summarizes the procedure for one event time.

\begin{algorithm}[t]
\caption{Causal state estimation at an event time $t$}
\label{alg:framework}
\KwIn{reports $\{r_{v,i}\}$, event time $t$}
\KwOut{estimated state $\hat{\mathbf{S}}(t)\in\mathbb{R}^{V\times K}$}
$\mathcal{E}_t\leftarrow\{r_{v,i}:\tau_{v,i}\le t,\ \alpha_{v,i}\le t\}$\tcp*{available reports only}
\ForEach{report $r_{v,i}\in\mathcal{E}_t$}{
    $\mathbf{e}_{v,i}\leftarrow\mathrm{Embed}(r_{v,i})$\;
}
\ForEach{channel $v\in\mathcal{V}$}{
$\mathbf{z}_v\leftarrow\mathrm{Encode}\bigl(\{(\mathbf{e}_{v,i},\,t-\tau_{v,i})\}_{i}\bigr)$\tcp*{recent reports of $v$}
% $\boldsymbol{\delta}_v\leftarrow\mathrm{Describe}\bigl(\mathbf{m}_v,\{r_{v,i}\in\mathcal{E}_t\}\bigr)$\tcp*{channel descriptor}
}
$\{\mathbf{z}'_v\}_{v\in\mathcal{V}}\leftarrow\mathrm{CrossChannel}\bigl(\{\mathbf{z}_v\}_{v\in\mathcal{V}}\bigr)$\;
\ForEach{channel $v\in\mathcal{V}$}{
  \eIf{$v$ reports at $t$, with value $y_{v,i}$}{
    $\hat{\mathbf{q}}_v(t)\leftarrow y_{v,i}\,\mathbf{1}_K$\tcp*{keep the observed value}
  }{
    $\hat{\mathbf{q}}_v(t)\leftarrow\mathrm{QuantileHead}(\mathbf{z}'_v)$\;
  }
}
\Return{$\hat{\mathbf{S}}(t)=\bigl[\hat{\mathbf{q}}_1(t),\dots,\hat{\mathbf{q}}_V(t)\bigr]^\top$}\;
\end{algorithm}

\subsection{Value Embedding}
\label{sec:tokenization}

A reading such as $6.7$ means little on its own: it may be large for one
channel and negligible for another. Since the estimator must handle
sensors it has never seen, it cannot learn this context from channel
identities. Instead, each report is embedded by its value, read relative
to its own channel's history. The token of a report $r_{v,i}$ is
\begin{equation}
\mathbf{e}_{v,i}=E_{\mathrm{val}}\bigl(\tilde y_{v,i},\mu_v,\sigma_v\bigr),
\label{eq:token}
\end{equation}
where $\tilde y_{v,i}=(y_{v,i}-\mu_v)/\sigma_v$, and $\mu_v$ and
$\sigma_v$ are the time-weighted running mean and standard deviation of
channel $v$ over its reports available at $t$, so channels of very
different magnitudes share one scale. $E_{\mathrm{val}}$ encodes
$\tilde y_{v,i}$ with random Fourier features followed by a linear
layer, and also receives $\mu_v$ and $\sigma_v$ in compressed form, so
that the absolute magnitude is not lost. The embedding holds no
parameters tied to a particular channel, so the same weights apply to
any set of sensors, including those of systems never seen in training.
It holds no timestamp; the estimator adds each report's age
(Section~\ref{sec:architecture}). All statistics use only the reports
available at $t$, so the embedding adds no look-ahead.
\subsection{Causal State Estimation Architecture}
\label{sec:architecture}
With the report tokens defined above, the estimator first forms, for each channel, a sequence from its $L=64$ most recent reports admitted at event time $t$ (Section~\ref{sec:overview}), ordered from newest to oldest. Each slot combines the report token from Section~\ref{sec:tokenization}, an occupancy indicator, the standardized value $\tilde y_{v,i}$, and its age $\Delta_{v,i}=t-\tau_{v,i}$.

\textbf{Age encoding.}
To represent elapsed times across systems with different time scales, define $\bar{\Delta}=\max(1\,\mathrm{ms},\max_{v,i}\Delta_{v,i})$ and $\tilde{\Delta}=\Delta/\bar{\Delta}$. The age encoding combines this relative age, a Time2Vec representation~\cite{kazemi2019time2vec}, and an embedding of the span:
\begin{equation}
\boldsymbol{\psi}(\Delta) = \big[\,\omega_0\tilde{\Delta}+\varphi_0;\ \sin(\omega_l\tilde{\Delta}+\varphi_l)_{l=1}^{15};\ W_{\mathrm{span}}\log\!\big(1+\bar{\Delta}/\Delta_{\mathrm{ref}}\big)\,\big],
    \label{eq:age}
\end{equation}
where $\omega_l$ and $\varphi_l$ are learned frequencies and phases, $W_{\mathrm{span}}$ produces four span features, and $\Delta_{\mathrm{ref}}=100$\,ms. The age, token, and value features are concatenated and layer-normalized before encoding.

\textbf{Temporal and cross-channel encoding.}
A four-layer pre-norm Transformer~\cite{vaswani2017attention} with $D=64$ and four heads processes each channel's slots independently. Learned slot-position embeddings distinguish positions in the history, and a causal mask restricts each slot to itself and older reports; Section~\ref{sec:ablation} compares these embeddings with GRAPE, which reads each slot's age inside attention. A learned seed query pools the encoded slots into a channel representation $\mathbf{z}_v$; a learned recency bias lets its heads emphasize different history lengths~\cite{lee2019settransformerframeworkattentionbased}.
A Transformer layer then maps $\{\mathbf{z}_v\}_{v\in\mathcal{V}}$ to $\{\mathbf{z}'_v\}_{v\in\mathcal{V}}=\mathrm{CrossChannel}(\{\mathbf{z}_v\}_{v\in\mathcal{V}})$ without positional encodings. This exchange is permutation-equivariant and lets each channel's estimate use evidence from the others. Summarizing each channel before the exchange gives every channel the same budget of $L$ recent reports, so a channel that reports often does not crowd out one that reports rarely, and it keeps the cost of the exchange quadratic in the number of channels rather than in the total number of reports. The exchange thus compares channels through fixed-size summaries that already encode each channel's own dynamics. The price is that the timing of one channel's reports relative to another's reaches the exchange only through these summaries, which can limit how well the estimator exploits a tight coupling with a short delay between channels.
\textbf{Quantile head.}
For each channel without a report at $t$, a two-layer head maps its cross-channel representation $\mathbf{z}'_v$ to an ordered quantile ladder at levels $p_k$ defined in Section~\ref{sec:overview}. From its outputs $a_{v,1},\dots,a_{v,K}$, it forms an unconstrained first value and positive increments:
\begin{equation}
    \rho_{v,1}=a_{v,1},\qquad \rho_{v,k}=\rho_{v,k-1}+\operatorname{softplus}(a_{v,k}),\quad k=2,\dots,K.
    \label{eq:monotone}
\end{equation}
The ladder is anchored at the channel's latest reported value and rescaled by its history scale:
\begin{equation}
    \hat{q}_v(t;p_k) = y_v^{\mathrm{last}} + \sigma_v\,\rho_{v,k}.
    \label{eq:ladder}
\end{equation}

\subsection{Training Objective}
\label{sec:objective}

\textbf{Clean-state supervision.}
The value embedding and the estimator are trained jointly from scratch on the synthetic corpus of Section~\ref{sec:pretraining}, and are frozen
afterwards. A training example is an event time $t$ together with the
reports available at $t$. The loss is applied to the \emph{stale}
channels of the example: continuous channels that observe the plant and
are not inputs, that have at least one available observation before $t$,
that do not report at $t$, and whose clean value at $t$ is defined. Because
the simulator saves the noise-free trajectory beside the reports, the
target of a stale channel is its clean value $s_v(t)$, not a noisy
reading. A channel that reports at $t$ keeps its reported value
(Section~\ref{sec:overview}) and contributes no loss.

\textbf{Loss.}
Each quantile is scored with the pinball loss
$\ell_p(u)=u\,\bigl(p-\mathds{1}[u<0]\bigr)$. Twice its mean over the
level grid approximates the \ac{crps}~\cite{gneiting2007strictly}. The
pinball loss is minimized by the true quantiles, but a low value alone
does not establish calibrated intervals. Errors are divided by a
per-channel scale so that channels of very different magnitudes
contribute comparably,
\begin{equation}
    \beta_v=\max\bigl(\sigma_v,\ 10^{-2}\,|y_v^{\mathrm{last}}|,\ 10^{-2}\bigr),
    \label{eq:loss_scale}
\end{equation}
where $\sigma_v$ and $y_v^{\mathrm{last}}$ are the scale and the latest
observation that anchor the ladder in Eq.~\eqref{eq:ladder}. The two
floors keep a channel that barely moved in its history from dominating
the loss. With $\mathcal{B}$ the set of stale channel instances in a
batch, the objective is
\begin{equation}
    \mathcal{L}(\theta)=\frac{2}{|\mathcal{B}|\,K}\sum_{(t,v)\in\mathcal{B}}\ \sum_{k=1}^{K}
    \ell_{p_k}\!\Bigl(\frac{s_v(t)-\hat q_v(t;p_k)}{\beta_v}\Bigr).
    \label{eq:loss}
\end{equation}
The ladder is monotone by construction (Eq.~\eqref{eq:monotone}), so no
quantile-crossing penalty is needed.

\textbf{Event-time sampling.}
Each episode is divided into 32 cells of equal length. In every epoch,
one issue time is drawn uniformly within each cell, and the example's
event time $t$ is the latest report time available at that issue time. 
Each active episode thus yields 32 examples whose histories, report ages and
sets of stale channels change from epoch to epoch. Validation uses the
centre of each cell instead, so its examples stay fixed across epochs.

% \textbf{Dimension dropout.}
% So that the model remains useful where units are not declared, the
% dimension of each channel is withheld during training with probability
% $p_{\mathrm{drop}}$. A withheld channel is encoded with the
% \emph{unknown} dimension embedding of Section~\ref{sec:tokenization} in
% both its tokens and its descriptor. The draw is made once per channel
% and episode, so a channel stays undeclared over its whole history, as a
% missing unit would be in practice. $p_{\mathrm{drop}}$ is zero for the
% first five epochs and then rises linearly to $0.5$ over the next twenty.
% Validation and test windows keep every declared dimension. The tokenizer
% thus learns to exploit declared units without relying on them.
\section{Experimental Study}

\subsection{Experimental Setup}

\subsubsection{Pretraining Dataset}
\label{sec:pretraining}
The corpus consists of synthetic trajectories of controlled and autonomous dynamical systems,
built to resemble industrial telemetry. Every system is drawn from one of
eighteen families with randomized physical parameters.

\paragraph{Families.}
\begin{itemize}[leftmargin=*, itemsep=0.2em]
    \item \textbf{\ac{lti} plants:} random stable linear systems,
    in which each eigenvalue pair oscillates with probability 0.5; lumped
    thermal RC networks over random graph topologies; and armature-controlled
    DC motors~\cite{franklin2019feedback}.
    \item \textbf{Mechanical systems:} mass-spring-damper chains of random
    length, and cart-pole rigs~\cite{barto1983neuronlike}.
    \item \textbf{Process and energy plants:} an exothermic continuous
    stirred-tank reactor (CSTR)~\cite{henson1997nonlinear}, a reactor-separator plant of two CSTRs and a
    flash separator, and a single-shaft gas turbine~\cite{rowen1983simplified}.
    \item \textbf{Nonlinear and chaotic systems:} classical oscillators (Van
    der Pol~\cite{vanderpol1926relaxation}, Duffing~\cite{duffing1918erzwungene} and the double pendulum); Kuramoto phase-oscillator
    networks~\cite{kuramoto1975self} on random Erd\H{o}s-R\'enyi graphs~\cite{erdos1959random}; Lorenz-96 lattices~\cite{lorenz1996predictability}, with a
    forcing drawn from 1 to 10 that spans the periodic and chaotic regimes; chaotic flows
    from the dysts catalog~\cite{gilpin2021chaos}; and published ODE models (a damped oscillator and
    Lotka-Volterra~\cite{lotka1925elements,volterra1926fluctuations}).
    \item \textbf{Composite systems:} pairs of linear, thermal, electrical or
    mechanical systems joined by coupling, cascade or feedback, and systems
    with bilinear control-state coupling, $A_{\text{eff}}(u) = A + \sum_i u_i
    G_i$.
    \item \textbf{Spatially distributed systems:} the 1-D heat and viscous
    Burgers~\cite{burgers1948mathematical} equations on a Dirichlet interval, and the chaotic
    Kuramoto-Sivashinsky equation~\cite{kuramoto1978diffusion,sivashinsky1977nonlinear} on a periodic ring with domain length 22 to
    40. All three are discretized by the method of lines, with a grid spacing
    of 0.45 to 0.6 for Kuramoto-Sivashinsky.
    \item \textbf{Tokamak core transport:} plasma scenarios simulated with the
    external solver TORAX~\cite{citrin2024torax}, with the plasma current drawn from 8 to 12\,MA. Each
    scenario reports four core profiles on the radial grid.
\end{itemize}

\paragraph{Control.}
Directly driven systems receive sinusoidal or step inputs, or run in closed
loop under PID or LQR control. In some families the PID gains stay untuned. A
separate set of the non-PDE families runs under a sampled setpoint cascade.
There, the excitation (sinusoid, step, APRBS or none) acts on the setpoint and
the cascade closes the loop. TORAX scenarios receive APRBS inputs only. Some systems receive no input:
the dysts flows and part of the heat and Burgers draws evolve
autonomously. The Duffing oscillator also receives a periodic drive that
is not recorded as a channel.

\paragraph{Solvers.}
The choice of integrator follows the stiffness and structure of each family.
The non-PDE families are integrated with fixed-step fourth-order Runge-Kutta
in batched PyTorch~\cite{butcher2016numerical}. The PDE families are stiff, so we integrate them with the
adaptive LSODA solver~\cite{petzold1983automatic}. For the three LTI
families, a further set of systems is discretized exactly by zero-order hold
and driven by process noise of intensity $Q_c = 0.05^2 I$. The noise is
discretized exactly as $Q_d = \int_0^{\Delta t} e^{As} Q_c e^{A^\top s}\,ds$,
so its stationary statistics stay correct. It is the only part of the corpus
with process noise. TORAX advances with its own solver and is sampled every
64\,ms. In all other families, each system's time step is set to about one
eighth of its fastest time constant, snapped to $64\,\text{ms} \cdot 2^k$
with $k \in [-6, 6]$, so steps range from 1\,ms to about 4\,s.

\paragraph{Observation layer.}
We built the corpus in two stages. First, we simulated each system and saved
its clean states and commands at every step. Second, we realized an
observation layer over these states that reproduces the irregularity of plant
historians. With probability 0.5, a system is under-observed and keeps a
random 50 to 100\% of its states; otherwise it keeps all of them. If the kept
states leave a mode unobservable at the operating point, the selection is
redrawn, and the system is rejected after repeated failures. TORAX scenarios
skip this check. Plant states carry additive Gaussian noise with standard
deviation 0.02. Measured actuator positions carry noise with standard
deviation 0.01, and commands are recorded without noise.
Both standard deviations are fixed and the same for every channel, in
the channel's own units. Each measured
channel has candidate report times every 1 to 8 steps. At a candidate time,
the channel reports if its clean value has moved by more than 0.5\% of its
episode range since its last report, or if 32 or more steps have passed
without a report. Each channel reports with a delay of 8 to 64 steps with
probability 0.15, and starts partway through the first half of the episode
with probability 0.1. With probability 0.2, an episode holds its control
input at its initial value. Under a cascade, the hold acts on the setpoint,
and the inner loops keep regulating. With probability 0.25, an episode
receives one event: a control step, a sensor bias or a stuck sensor. We also
add derived channels (totals, differences, averages, products and ratios of
visible states), numbering about 20\% of each system's state and command
count. No observation step feeds back into the dynamics, so the clean
trajectories give the value of nearly every channel at every step, including
the steps where the channel does not report.
The corpus has 77{,}000 systems and 135{,}137 episodes of 2{,}048 steps, split
by system into 96{,}590 training, 12{,}167 validation and 26{,}380 test
episodes. The oscillator and coupled families appear only in the test split.
The campaigns that contain the linear family were drawn twice, with new
plants in the second draw.

\subsection{Results}
To evaluate the estimator and its uses, we divide the evaluation into
three tasks; in all of them, its pre-trained weights stay frozen.
Section~\ref{sec:res-se} tests \emph{zero-shot state estimation}: the
estimator reconstructs readings withheld from public plant recordings,
using only the readings available up to that time.
Section~\ref{sec:res-resampling} uses it to supply the current state at
the last step of the input of a \ac{tsfm} forecasting zero-shot, and
Section~\ref{sec:res-readout} trains only a small \emph{read-out} on top
of it for forecasting. Every metric below is
macro-averaged over channels: it is first averaged over the test points
of each channel and then across channels, so that a densely sampled
sensor does not outweigh a sparsely sampled one. For a score $e_j$
computed at each test point $j$,
\begin{equation}
\mathcal{M}[e_j]=\frac{1}{|\mathcal{V}_{\mathrm{e}}|}\sum_{v\in\mathcal{V}_{\mathrm{e}}}\frac{1}{|\mathcal{I}_v|}\sum_{j\in\mathcal{I}_v}e_j,
\label{eq:macro}
\end{equation}
where $\mathcal{V}_{\mathrm{e}}\subseteq\mathcal{V}$ is the set of
evaluated channels and $\mathcal{I}_v$ is the set of test points of
channel $v$, that is, the times at which its value is predicted and
compared with the recorded value.
\textbf{Mean squared error (MSE)} measures the squared deviation of the
point estimate $\hat y_j$ (the median, for a quantile model) from the
recorded value $y_j$, and weighs large errors most:
\begin{equation}
\mathrm{MSE}=\mathcal{M}\bigl[(\hat y_j-y_j)^2\bigr].
\label{eq:mse}
\end{equation}
\textbf{Mean absolute error (MAE)} measures the absolute deviation, and
is less sensitive to a few large errors:
\begin{equation}
\mathrm{MAE}=\mathcal{M}\bigl[\,|\hat y_j-y_j|\,\bigr].
\label{eq:mae}
\end{equation}
\textbf{Continuous ranked probability score (CRPS)} scores the whole
predictive distribution of a model that outputs a quantile $q_j(p)$ at
each level $p$. Since the models output quantiles at different levels,
we score all of them at the same levels, the deciles
$\mathcal{D}=\{0.1,\dots,0.9\}$. The \acp{tsfm} output the deciles
directly. The 21 levels $p_k=k/22$ of our estimator
(Eq.~\eqref{eq:target-rep}) contain only one decile, the median, so we
obtain each other decile by linear interpolation between the two
neighbouring levels; for example, $q_j(0.1)$ lies between $q_j(2/22)$
and $q_j(3/22)$. The same applies to every other model with a
21-quantile head (our read-out, Hi-Patch and ASTGI), and coverage and
the Winkler score below use the same deciles. We approximate the CRPS by
twice the mean pinball loss $\ell_p$ of Section~\ref{sec:objective}
over the deciles:
\begin{equation}
\mathrm{CRPS}=\mathcal{M}\Bigl[\frac{2}{|\mathcal{D}|}\sum_{p\in\mathcal{D}}
\ell_p\bigl(y_j-q_j(p)\bigr)\Bigr].
\label{eq:crps}
\end{equation}
\textbf{Coverage} is the share of recorded values inside the central
80\% interval $[\underline{q}_j,\overline{q}_j]=[q_j(0.1),q_j(0.9)]$; a calibrated model
reaches 0.8:
\begin{equation}
\mathrm{Cov}_{80}=\mathcal{M}\bigl[\mathds{1}[\underline{q}_j\le y_j\le\overline{q}_j]\bigr].
\label{eq:coverage}
\end{equation}
\textbf{Winkler score} adds to the width of the same interval a penalty
of $2/(1-0.8)$ times the distance of each value that falls outside it,
so a lower score is better:
\begin{equation}
\mathrm{W}_{80}=\mathcal{M}\Bigl[(\overline{q}_j-\underline{q}_j)
+\tfrac{2}{0.2}(\underline{q}_j-y_j)\,\mathds{1}[y_j<\underline{q}_j]
+\tfrac{2}{0.2}(y_j-\overline{q}_j)\,\mathds{1}[y_j>\overline{q}_j]\Bigr].
\label{eq:winkler}
\end{equation}

\paragraph{Scoring against recorded readings.}
In pre-training, the target is the true, noise-free value of a channel,
which the simulator provides (Section~\ref{sec:objective}). On real
systems this value is not known, so every metric compares the estimate
with the recorded reading, which also contains measurement noise. Two
consequences follow. First, even an exact estimate of the true value has
a nonzero squared error, equal on average to the noise variance for zero-mean measurement noise. Second,
our intervals describe the uncertainty about the true value, not about
the noisy reading, which may reduce empirical coverage of the recorded readings below 80\% when the noise is large compared with that uncertainty; the
\acp{tsfm}, which forecast the recorded readings themselves, do not have
this disadvantage. On the four systems of Table~\ref{tab:se-plants},
our intervals cover fewer than 80\% of the recorded readings on three,
and most clearly on ball-and-beam and winding; this is consistent with
the effect, although we do not separate it from miscalibration.
\subsubsection{Zero-Shot State Estimation}
\label{sec:res-se}

State estimation asks for the current value of every sensor, including
sensors that have not reported recently. We denote by $t_0$ the time of
the state to estimate. At $t_0$, a subset
$\mathcal{S}_{t_0}\subseteq\mathcal{V}$ of the channels has no reading,
because these channels report at a lower rate or because their readings
were withheld. For each $v\in\mathcal{S}_{t_0}$, the model estimates
$s_v(t_0)$ only from the reports available at $t_0$,
\begin{equation}
\hat s_v(t_0)=\Phi\bigl(v,\mathcal{E}_{t_0}\bigr),\qquad
\mathcal{E}_{t_0}=\{r_{v',i}:\tau_{v',i}\le t_0,\ \alpha_{v',i}\le t_0\},
\label{eq:se-task}
\end{equation}
that is, the set $\mathcal{E}_t$ of Algorithm~\ref{alg:framework} at
$t=t_0$. On a real system the true value $s_v(t_0)$ is not known, so we
score the estimate against the recorded reading that was withheld. Since
$\mathcal{E}_{t_0}$ holds no report after $t_0$, the estimate is causal
and can be made online. Our estimator reads
$\mathcal{E}_{t_0}$ as it is, without resampling it to a grid, and
returns 21 quantiles of $s_v(t_0)$ for every channel in
$\mathcal{S}_{t_0}$; nothing is trained on the evaluation data. Persistence,
which holds each channel's last reading,
is the reference.

\paragraph{State estimation using \acp{tsfm}.}
\acp{tsfm} are built to forecast, so we pose the estimate as a forecast
with covariates. For each channel $v\in\mathcal{S}_{t_0}$, Chronos-2~\cite{ansari2025chronos2univariateuniversalforecasting},
TimesFM-3~\cite{timesfm3} and Timestral-209M~\cite{petralia2026timestral} forecast the value of $v$
at $t_0$ from its own history, and receive the readings of every other
channel up to and including $t_0$ as covariates, so they see the same
reports $\mathcal{E}_{t_0}$ as our estimator. TimesFM-3 accepts at most
31 covariates. All three run zero-shot with their published weights, and
their point estimate is the median of their predicted deciles.

\paragraph{Sampling each channel at its own rate.}
How sparsely a channel can be read depends on how fast it changes.
Thinning all channels by the same factors makes the task trivial for
slow channels, which persistence already tracks, and ill-posed for fast
ones, whose withheld values are no longer determined by the readings
that remain. We therefore thin each channel according to its own
bandwidth. On the training split, we estimate the power spectrum of each
measured channel $v$ with Welch's method and take its bandwidth $B_v$ as
the frequency below which 95\% of its energy above zero frequency lies.
Reading the channel at its Nyquist rate $2B_v$ would preserve this band,
and with a margin $\gamma=2$ the channel keeps one of every
\begin{equation}
N_v=\min\Bigl(\Bigl\lfloor\frac{f_v}{2\gamma B_v}\Bigr\rfloor,\;N_{\max}\Bigr)
\label{eq:nyquist-stride}
\end{equation}
of its own readings, where $f_v$ is its native sampling rate and
$N_{\max}$ is half the history length, so that every window holds at
least two readings of each channel. Each channel starts at a random
phase, so the channels report at different times. A channel with
$N_v=1$ changes too fast to be thinned and is kept whole as context, as
are the control inputs. The remaining readings thus carry each channel's
dominant dynamics, but recovering a withheld value from past readings
alone, without the reading that follows it, remains a challenging task.

\paragraph{Results on public benchmarks.}
We apply this task to four public benchmark systems, all recordings of
physical systems: Silverbox, an electronic implementation of a nonlinear
mass--spring--damper oscillator~\cite{wigren2013three}; the PRONTO
multiphase flow facility~\cite{stief2019heterogeneous}; and the
ball-and-beam and industrial winding systems of the DaISy
database~\cite{demoor1997daisy}. Each test window asks, at its last step
$t_0$, for every thinned channel whose reading at $t_0$ was withheld,
given 64 steps of history. Test windows are drawn at random among such
steps, and we repeat the evaluation on three test draws, each of which
redraws the phase of every channel's thinning and the sample of test
windows.
Table~\ref{tab:se-plants} shows that our estimator attains the lowest
MSE, CRPS and Winkler score on all four systems, and the lowest MAE on
three, although the \acp{tsfm} read the same history and are far larger.
Its intervals cover fewer than 80\% of the readings on ball-and-beam and
winding, yet remain closer to calibrated than those of TimesFM-3, which
are too narrow on every system, while those of Timestral-209M are far
too wide on PRONTO. Since our estimator was pre-trained only on
simulated systems, these results show that what it learned about
dynamical systems transfers to recorded systems it has never seen,
without any training on them.

\begin{table}[t]
\centering
\caption{Zero-shot state estimation on four public benchmark systems,
with each channel thinned at its own bandwidth. Each entry is the mean
and standard deviation over three test draws. Lower is better, except
for coverage, whose target is 80\%. The best value per system and metric
is in bold.}
\label{tab:se-plants}
\small
\setlength{\tabcolsep}{4pt}
\begin{tabular}{@{}llrrrr@{}}
\toprule
Metric & Model & Silverbox & PRONTO & Ball-and-beam & Winding \\
\midrule
MSE              & Persistence    & 1.03{\scriptsize$\pm$0.02} & 0.0403{\scriptsize$\pm$0.0024} & 0.156{\scriptsize$\pm$0.016} & 0.184{\scriptsize$\pm$0.006} \\
                 & Chronos-2      & 0.737{\scriptsize$\pm$0.008} & 0.0459{\scriptsize$\pm$0.0016} & 0.126{\scriptsize$\pm$0.029} & 0.184{\scriptsize$\pm$0.016} \\
                 & TimesFM-3      & 0.413{\scriptsize$\pm$0.010} & 0.0427{\scriptsize$\pm$0.0018} & 0.178{\scriptsize$\pm$0.050} & 0.182{\scriptsize$\pm$0.015} \\
                 & Timestral-209M & 0.608{\scriptsize$\pm$0.007} & 0.0412{\scriptsize$\pm$0.0010} & 0.127{\scriptsize$\pm$0.028} & 0.175{\scriptsize$\pm$0.012} \\
                 & Ours           & \textbf{0.350}{\scriptsize$\pm$0.007} & \textbf{0.0363}{\scriptsize$\pm$0.0007} & \textbf{0.106}{\scriptsize$\pm$0.024} & \textbf{0.164}{\scriptsize$\pm$0.003} \\
\midrule
MAE              & Persistence    & 0.714{\scriptsize$\pm$0.006} & 0.0670{\scriptsize$\pm$0.0011} & 0.307{\scriptsize$\pm$0.011} & 0.274{\scriptsize$\pm$0.011} \\
                 & Chronos-2      & 0.610{\scriptsize$\pm$0.004} & 0.0716{\scriptsize$\pm$0.0005} & 0.281{\scriptsize$\pm$0.024} & 0.300{\scriptsize$\pm$0.008} \\
                 & TimesFM-3      & 0.458{\scriptsize$\pm$0.005} & 0.0667{\scriptsize$\pm$0.0011} & 0.288{\scriptsize$\pm$0.060} & \textbf{0.251}{\scriptsize$\pm$0.010} \\
                 & Timestral-209M & 0.572{\scriptsize$\pm$0.003} & 0.0694{\scriptsize$\pm$0.0032} & 0.269{\scriptsize$\pm$0.012} & 0.271{\scriptsize$\pm$0.010} \\
                 & Ours           & \textbf{0.416}{\scriptsize$\pm$0.004} & \textbf{0.0638}{\scriptsize$\pm$0.0008} & \textbf{0.234}{\scriptsize$\pm$0.027} & 0.259{\scriptsize$\pm$0.009} \\
\midrule
CRPS             & Chronos-2      & 0.474{\scriptsize$\pm$0.003} & 0.0640{\scriptsize$\pm$0.0005} & 0.274{\scriptsize$\pm$0.009} & 0.241{\scriptsize$\pm$0.007} \\
                 & TimesFM-3      & 0.367{\scriptsize$\pm$0.004} & 0.0596{\scriptsize$\pm$0.0013} & 0.249{\scriptsize$\pm$0.047} & 0.216{\scriptsize$\pm$0.009} \\
                 & Timestral-209M & 0.439{\scriptsize$\pm$0.002} & 3.04{\scriptsize$\pm$0.03} & 0.317{\scriptsize$\pm$0.013} & 0.226{\scriptsize$\pm$0.007} \\
                 & Ours           & \textbf{0.328}{\scriptsize$\pm$0.003} & \textbf{0.0528}{\scriptsize$\pm$0.0006} & \textbf{0.197}{\scriptsize$\pm$0.019} & \textbf{0.215}{\scriptsize$\pm$0.009} \\
\midrule
Cov$_{80}$ (\%)  & Chronos-2      & 75.4{\scriptsize$\pm$0.5} & 88.8{\scriptsize$\pm$0.3} & \textbf{89.5}{\scriptsize$\pm$3.9} & \textbf{81.8}{\scriptsize$\pm$0.4} \\
                 & TimesFM-3      & 57.7{\scriptsize$\pm$0.4} & 36.8{\scriptsize$\pm$2.0} & 35.9{\scriptsize$\pm$14.6} & 53.4{\scriptsize$\pm$0.8} \\
                 & Timestral-209M & \textbf{81.2}{\scriptsize$\pm$0.2} & 89.9{\scriptsize$\pm$1.6} & 100.0{\scriptsize$\pm$0.0} & 90.9{\scriptsize$\pm$0.5} \\
                 & Ours           & 74.5{\scriptsize$\pm$0.3} & \textbf{79.8}{\scriptsize$\pm$0.3} & 53.6{\scriptsize$\pm$8.1} & 60.9{\scriptsize$\pm$3.0} \\
\midrule
W$_{80}$         & Chronos-2      & 2.72{\scriptsize$\pm$0.02} & 0.513{\scriptsize$\pm$0.003} & 2.28{\scriptsize$\pm$0.12} & 1.51{\scriptsize$\pm$0.05} \\
                 & TimesFM-3      & 2.27{\scriptsize$\pm$0.04} & 0.482{\scriptsize$\pm$0.018} & 1.87{\scriptsize$\pm$0.28} & 1.58{\scriptsize$\pm$0.06} \\
                 & Timestral-209M & 2.45{\scriptsize$\pm$0.01} & 107{\scriptsize$\pm$2} & 3.53{\scriptsize$\pm$0.26} & 1.58{\scriptsize$\pm$0.05} \\
                 & Ours           & \textbf{1.98}{\scriptsize$\pm$0.02} & \textbf{0.359}{\scriptsize$\pm$0.005} & \textbf{1.34}{\scriptsize$\pm$0.20} & \textbf{1.48}{\scriptsize$\pm$0.07} \\
\bottomrule
\end{tabular}
\end{table}

\subsubsection{Enhancing \texorpdfstring{\ac{tsfm}}{TSFM} Forecasts}
\label{sec:res-resampling}
Each \ac{tsfm} has its own mechanism for missing values, so an
\ac{imts} history can be passed to it directly: we place each channel's
readings on the time grid of the recording and leave every step without
a reading missing. Chronos-2 masks the missing steps out of its input,
Toto-2.0~\cite{toto2} masks them except in its final 32-step patch, where they hold
the last reading, Timestral-209M marks them as missing and carries the
last reading into them, and TimesFM-3 interpolates linearly across each
gap, which uses the next reading after the gap and is therefore not causal.
We ask whether filling these steps with our estimates of the state
improves the forecast. Three inputs differ only in the values of the
missing steps, with the \ac{tsfm} itself unchanged and zero-shot:
\emph{native}, where they are left to the model; \emph{zero-order hold}
(ZOH), where each holds the channel's last reading; and \emph{ours},
where each holds our estimate of the channel at that step, made only
from the readings up to that step. Because our estimator returns 21
quantiles, we build 21 histories, one per quantile level, run the
\ac{tsfm} on each, and average the 21 forecasts quantile by quantile, so
that the uncertainty of the estimate reaches the forecast. We evaluate
Chronos-2, TimesFM-3, Toto-2.0 and Timestral-209M on the four systems of
Section~\ref{sec:res-se}, with the same thinning and on the forecasting
windows of Section~\ref{sec:res-readout}: 64 steps of history and 16
steps ahead, without the future control inputs.

Table~\ref{tab:fill} shows that filling the history with our estimates
improves zero-shot \acp{tsfm} on most systems without modifying them. On
Silverbox and PRONTO, it lowers the MSE, MAE and CRPS of all four models
relative to both ZOH and native handling, most on Silverbox. Since ZOH
reads the same past readings as our estimator, this gain comes from a
better estimate of the missing values rather than from additional
information. On winding, our estimate improves TimesFM-3 and
Timestral-209M, and Chronos-2 in MAE and CRPS, but not Toto-2.0. On
ball-and-beam, whose 70 test windows make it the smallest test set, it
lowers the CRPS of three models, but the native handling of Chronos-2
and TimesFM-3 attains a lower MSE and MAE. Overall, our estimate lowers
the CRPS in 14 of the 16 model--system pairs, and it brings the
intervals of TimesFM-3, which are too narrow with native handling,
closer to 80\% coverage on every system.

\begin{table}[t]
\centering
\caption{Zero-shot forecasts, 16 steps ahead, of four \acp{tsfm} whose
missing history steps hold the channel's last reading (ZOH), are left to
the model (Nat.), or hold our causal estimate (Ours), on the four
systems of Table~\ref{tab:se-plants}. Lower is better, except for
coverage, whose target is 80\%. The best input per model, system and
metric is in bold.}
\label{tab:fill}
\footnotesize
\setlength{\tabcolsep}{2.6pt}
\begin{tabular}{@{}llrrrrrrrrrrrr@{}}
\toprule
 & & \multicolumn{3}{c}{Silverbox} & \multicolumn{3}{c}{PRONTO} & \multicolumn{3}{c}{Ball-and-beam} & \multicolumn{3}{c}{Winding} \\
\cmidrule(lr){3-5}\cmidrule(lr){6-8}\cmidrule(lr){9-11}\cmidrule(l){12-14}
Metric & Model & ZOH & Nat. & Ours & ZOH & Nat. & Ours & ZOH & Nat. & Ours & ZOH & Nat. & Ours \\
\midrule
MSE              & Chronos-2      & 1.06 & 1.05 & \textbf{0.719} & 0.142 & 0.152 & \textbf{0.133} & 0.729 & \textbf{0.558} & 0.711 & 1.24 & \textbf{1.20} & \textbf{1.20} \\
                 & TimesFM-3      & 0.958 & 0.831 & \textbf{0.746} & 0.132 & 0.144 & \textbf{0.128} & 0.751 & \textbf{0.574} & 0.659 & 1.17 & 1.16 & \textbf{1.08} \\
                 & Toto-2.0       & 0.982 & 1.01 & \textbf{0.712} & 0.127 & 0.131 & \textbf{0.126} & 0.570 & \textbf{0.563} & 0.584 & 1.09 & \textbf{1.01} & 1.05 \\
                 & Timestral-209M & 0.949 & 0.816 & \textbf{0.705} & 0.128 & 0.138 & \textbf{0.126} & 0.542 & 0.599 & \textbf{0.470} & 0.993 & 1.03 & \textbf{0.955} \\
\midrule
MAE              & Chronos-2      & 0.733 & 0.752 & \textbf{0.615} & 0.130 & 0.139 & \textbf{0.125} & 0.705 & \textbf{0.607} & 0.638 & 0.844 & 0.852 & \textbf{0.829} \\
                 & TimesFM-3      & 0.708 & 0.659 & \textbf{0.629} & 0.127 & 0.128 & \textbf{0.123} & 0.713 & \textbf{0.608} & 0.650 & 0.794 & 0.789 & \textbf{0.775} \\
                 & Toto-2.0       & 0.715 & 0.726 & \textbf{0.613} & 0.122 & 0.125 & \textbf{0.120} & 0.607 & 0.612 & \textbf{0.598} & 0.797 & \textbf{0.767} & 0.785 \\
                 & Timestral-209M & 0.706 & 0.662 & \textbf{0.610} & 0.123 & 0.125 & \textbf{0.120} & 0.593 & 0.649 & \textbf{0.540} & 0.740 & 0.754 & \textbf{0.729} \\
\midrule
CRPS             & Chronos-2      & 0.577 & 0.583 & \textbf{0.481} & 0.110 & 0.113 & \textbf{0.104} & 0.567 & 0.578 & \textbf{0.514} & 0.672 & 0.661 & \textbf{0.650} \\
                 & TimesFM-3      & 0.555 & 0.525 & \textbf{0.492} & 0.116 & 0.109 & \textbf{0.106} & 0.643 & \textbf{0.551} & 0.556 & 0.633 & 0.633 & \textbf{0.603} \\
                 & Toto-2.0       & 0.569 & 0.575 & \textbf{0.482} & 0.102 & 0.105 & \textbf{0.0992} & 0.510 & 0.549 & \textbf{0.489} & 0.621 & \textbf{0.596} & 0.606 \\
                 & Timestral-209M & 0.548 & 0.514 & \textbf{0.477} & 0.105 & 0.167 & \textbf{0.0998} & 0.509 & 0.514 & \textbf{0.467} & 0.583 & 0.591 & \textbf{0.568} \\
\midrule
Cov$_{80}$ (\%)  & Chronos-2      & 67.3 & \textbf{82.0} & 73.1 & 65.1 & \textbf{80.5} & 72.3 & 48.1 & 57.7 & \textbf{69.4} & 63.8 & \textbf{69.2} & 68.3 \\
                 & TimesFM-3      & 68.7 & 63.0 & \textbf{71.2} & 71.0 & 44.0 & \textbf{78.1} & 34.2 & 20.6 & \textbf{45.9} & 69.5 & 65.5 & \textbf{74.9} \\
                 & Toto-2.0       & 65.7 & \textbf{68.7} & 68.4 & 66.6 & 57.0 & \textbf{73.8} & 48.3 & 46.5 & \textbf{56.9} & 70.6 & \textbf{74.5} & 74.2 \\
                 & Timestral-209M & 73.1 & \textbf{79.5} & 74.1 & 64.5 & \textbf{83.8} & 74.3 & 55.4 & \textbf{89.7} & 69.5 & 75.5 & \textbf{81.1} & 77.6 \\
\midrule
W$_{80}$         & Chronos-2      & 3.44 & 3.39 & \textbf{2.81} & 0.785 & 0.781 & \textbf{0.722} & 3.68 & 4.85 & \textbf{3.32} & 4.12 & \textbf{3.78} & 3.82 \\
                 & TimesFM-3      & 3.26 & 3.19 & \textbf{2.86} & 1.00 & \textbf{0.787} & 0.825 & 4.99 & 4.62 & \textbf{3.91} & 3.88 & 3.97 & \textbf{3.48} \\
                 & Toto-2.0       & 3.50 & 3.48 & \textbf{2.86} & 0.706 & 0.722 & \textbf{0.669} & 3.09 & 4.38 & \textbf{3.05} & 3.65 & \textbf{3.45} & 3.46 \\
                 & Timestral-209M & 3.13 & 2.94 & \textbf{2.79} & 0.775 & 3.01 & \textbf{0.699} & 3.27 & \textbf{3.26} & 3.34 & 3.47 & 3.53 & \textbf{3.31} \\
\bottomrule
\end{tabular}
\end{table}

\subsubsection{Small Read-out Forecasting}
\label{sec:res-readout}

To test whether the estimator's output is a useful representation for
forecasting, we keep it frozen and train only a small residual read-out
on top of it. The state estimate alone describes only the present, while
a forecast also needs to know how the system arrived there. For every
channel, the read-out therefore takes both the estimator's 21 quantiles
of the present value and its internal state at the newest reading, which
summarizes the channel's past readings and their relation to the other
channels. It projects the two linearly and, with a three-layer MLP that
also reads an embedding of the lead time, predicts a correction to each
of the 21 quantiles at each requested lead time. The corrections are
added to the estimator's quantiles of the present value, and the sums
are sorted so that the quantiles stay monotone. Since the last layer of
the MLP starts at zero, the untrained read-out holds the current state
estimate over the whole horizon, and training only has to learn how the
state moves away from it. The read-out is trained on the pinball loss,
stops early on its validation loss and is tested at the weights with the
lowest validation loss.

We forecast the four systems of Section~\ref{sec:res-se}, with each
channel thinned at its own bandwidth as there. Each window holds 64
steps of history up to $t_0$ and asks for every measured channel at each
of the 16 steps after $t_0$; the control inputs after $t_0$ are not
given. We compare the read-out with two groups of baselines.
Hi-Patch~\cite{luo2025hipatch} and
ASTGI~\cite{liu2026astgiadaptivespatiotemporalgraph} are \ac{imts}
forecasters whose every weight is trained on the plant, with the same
21-quantile output, loss and stopping rule as our read-out; we ran them
on every system except Silverbox. Chronos-2, TimesFM-3, Toto-2.0 and
Timestral-209M forecast zero-shot from every channel's history, with the
missing steps left to their native handling
(Section~\ref{sec:res-resampling}).

Table~\ref{tab:readout} shows that a small read-out on the frozen
estimator forecasts more accurately than every zero-shot \ac{tsfm} on
Silverbox, ball-and-beam and winding, by a wide margin, and is close to
the best of them on PRONTO, where it attains the lowest CRPS and Winkler
score. It also outperforms ASTGI on every system where ASTGI was run,
and Hi-Patch on PRONTO, while Hi-Patch, trained in full on the plant, is
the most accurate model on ball-and-beam and winding. Adapting the
estimator to forecasting thus costs only the training of a small
read-out, which already surpasses general-purpose forecasters that are
orders of magnitude larger, although a forecaster trained in full can
still be more accurate on some plants.

\begin{table}[t]
\centering
\caption{Forecasting 16 steps ahead on the four systems of
Table~\ref{tab:se-plants}, with the same thinning. Hi-Patch and ASTGI
train every weight on the plant and were not run on Silverbox (--); the
\acp{tsfm} forecast zero-shot; our read-out trains only a small head on
the frozen estimator. Every trained model uses the weights with the
lowest validation loss, except for the entries marked $^\dagger$, which
were scored only at the final weights. Lower is better, except for
coverage, whose target is 80\%. The best value per system and metric is
in bold.}
\label{tab:readout}
\small
\setlength{\tabcolsep}{4pt}
\begin{tabular}{@{}llrrrr@{}}
\toprule
Metric & Model & Silverbox & PRONTO & Ball-and-beam & Winding \\
\midrule
MSE              & Hi-Patch       & -- & 0.640 & \textbf{0.104} & \textbf{0.276} \\
                 & ASTGI          & -- & 1.74 & 1.15 & 1.05 \\
                 & Chronos-2      & 1.05 & 0.152 & 0.558 & 1.20 \\
                 & TimesFM-3      & 0.831 & 0.144 & 0.574 & 1.16 \\
                 & Toto-2.0       & 1.01 & \textbf{0.131} & 0.563 & 1.01 \\
                 & Timestral-209M & 0.816 & 0.138 & 0.599 & 1.03 \\
                 & Ours           & \textbf{0.537} & 0.133 & 0.319 & 0.552 \\
\midrule
MAE              & Hi-Patch       & -- & 0.279 & \textbf{0.252} & \textbf{0.369} \\
                 & ASTGI          & -- & 0.461 & 0.925 & 0.840 \\
                 & Chronos-2      & 0.752 & 0.139 & 0.607 & 0.852 \\
                 & TimesFM-3      & 0.659 & 0.128 & 0.608 & 0.789 \\
                 & Toto-2.0       & 0.726 & \textbf{0.125} & 0.612 & 0.767 \\
                 & Timestral-209M & 0.662 & \textbf{0.125} & 0.649 & 0.754 \\
                 & Ours           & \textbf{0.536} & 0.127 & 0.470 & 0.553 \\
\midrule
CRPS             & Hi-Patch       & -- & 0.253 & \textbf{0.193} & \textbf{0.318}$^\dagger$ \\
                 & ASTGI          & -- & 0.420 & 0.649$^\dagger$ & 0.587$^\dagger$ \\
                 & Chronos-2      & 0.583 & 0.113 & 0.578 & 0.661 \\
                 & TimesFM-3      & 0.525 & 0.109 & 0.551 & 0.633 \\
                 & Toto-2.0       & 0.575 & 0.105 & 0.549 & 0.596 \\
                 & Timestral-209M & 0.514 & 0.167 & 0.514 & 0.591 \\
                 & Ours           & \textbf{0.432} & \textbf{0.102}$^\dagger$ & 0.366 & 0.431 \\
\midrule
Cov$_{80}$ (\%)  & Hi-Patch       & -- & 57.3 & \textbf{80.6} & 45.3$^\dagger$ \\
                 & ASTGI          & -- & 58.7 & 93.0$^\dagger$ & 76.4$^\dagger$ \\
                 & Chronos-2      & 82.0 & \textbf{80.5} & 57.7 & 69.2 \\
                 & TimesFM-3      & 63.0 & 44.0 & 20.6 & 65.5 \\
                 & Toto-2.0       & 68.7 & 57.0 & 46.5 & 74.5 \\
                 & Timestral-209M & \textbf{79.5} & 83.8 & 89.7 & \textbf{81.1} \\
                 & Ours           & 83.9 & 74.1$^\dagger$ & 72.1 & 84.9 \\
\midrule
W$_{80}$         & Hi-Patch       & -- & 2.11 & \textbf{1.12} & \textbf{2.26}$^\dagger$ \\
                 & ASTGI          & -- & 3.66 & 2.73$^\dagger$ & 3.38$^\dagger$ \\
                 & Chronos-2      & 3.39 & 0.781 & 4.85 & 3.78 \\
                 & TimesFM-3      & 3.19 & 0.787 & 4.62 & 3.97 \\
                 & Toto-2.0       & 3.48 & 0.722 & 4.38 & 3.45 \\
                 & Timestral-209M & 2.94 & 3.01 & 3.26 & 3.53 \\
                 & Ours           & \textbf{2.64} & \textbf{0.679}$^\dagger$ & 1.93 & 2.54 \\
\bottomrule
\end{tabular}
\end{table}

\subsection{Ablation Study}
\label{sec:ablation}

\paragraph{Time embedding.}
Our estimator reads where each slot sits in the history through learned
slot-position embeddings, and reads its age only as an input feature
(Eq.~\eqref{eq:age}). An alternative is to read age inside attention:
GRAPE~\cite{zhang2026grouprepresentationalpositionencoding} extends
rotary position embeddings~\cite{su2023roformerenhancedtransformerrotary}
from token indices to any scalar phase. In a variant of our estimator,
each layer of the per-channel Transformer replaces the slot-position
embeddings with the phase $\phi_{v,i}=\log(1+\Delta_{v,i}/\tau)$, with
$\tau=100$\,ms, and applies both forms of GRAPE: it rotates the queries
and keys by angles proportional to the phase, and adds to each attention
score a non-positive bias, linear in the phase gap and gated by the query
and the key. Attention then depends on the ratio of two slots' ages
rather than on their positions. The variant keeps the age features, is
pre-trained from scratch on the same corpus with the same recipe, and is
then trained further, so it receives more training than our estimator.

Table~\ref{tab:ablation-time} shows that our design is more accurate. It
attains a lower MAE, CRPS and Winkler score than the GRAPE variant on all
four systems, a lower MSE on three, and coverage closer to 80\% on all
four; only on winding is the MSE of the GRAPE variant lower, by less than
the spread across draws. One explanation is that the slot index tells
attention how many reports separate two slots, which the ratio of their
ages does not, while the age features already give each slot its own age.

\begin{table}[t]
\centering
\caption{Ablation of the time embedding on the four systems of
Table~\ref{tab:se-plants}, with the same thinning. \emph{Ours} reads
each slot's position through learned embeddings, as in
Table~\ref{tab:se-plants}; \emph{GRAPE-M+A} replaces them with both forms
of GRAPE. Each entry is the mean and standard deviation over three test
draws. Lower is better, except for coverage, whose target is 80\%. The
best value per system and metric is in bold.}
\label{tab:ablation-time}
\small
\setlength{\tabcolsep}{4pt}
\begin{tabular}{@{}llrrrr@{}}
\toprule
Metric & Model & Silverbox & PRONTO & Ball-and-beam & Winding \\
\midrule
MSE              & GRAPE-M+A  & 0.394{\scriptsize$\pm$0.007} & 0.0410{\scriptsize$\pm$0.0015} & 0.116{\scriptsize$\pm$0.017} & \textbf{0.161}{\scriptsize$\pm$0.009} \\
                 & Ours       & \textbf{0.350}{\scriptsize$\pm$0.007} & \textbf{0.0363}{\scriptsize$\pm$0.0007} & \textbf{0.106}{\scriptsize$\pm$0.024} & 0.164{\scriptsize$\pm$0.003} \\
\midrule
MAE              & GRAPE-M+A  & 0.440{\scriptsize$\pm$0.004} & 0.0673{\scriptsize$\pm$0.0008} & 0.249{\scriptsize$\pm$0.015} & 0.265{\scriptsize$\pm$0.012} \\
                 & Ours       & \textbf{0.416}{\scriptsize$\pm$0.004} & \textbf{0.0638}{\scriptsize$\pm$0.0008} & \textbf{0.234}{\scriptsize$\pm$0.027} & \textbf{0.259}{\scriptsize$\pm$0.009} \\
\midrule
CRPS             & GRAPE-M+A  & 0.351{\scriptsize$\pm$0.003} & 0.0559{\scriptsize$\pm$0.0005} & 0.212{\scriptsize$\pm$0.014} & 0.225{\scriptsize$\pm$0.010} \\
                 & Ours       & \textbf{0.328}{\scriptsize$\pm$0.003} & \textbf{0.0528}{\scriptsize$\pm$0.0006} & \textbf{0.197}{\scriptsize$\pm$0.019} & \textbf{0.215}{\scriptsize$\pm$0.009} \\
\midrule
Cov$_{80}$ (\%)  & GRAPE-M+A  & 74.1{\scriptsize$\pm$0.2} & 69.6{\scriptsize$\pm$0.5} & 51.1{\scriptsize$\pm$4.8} & 50.8{\scriptsize$\pm$2.5} \\
                 & Ours       & \textbf{74.5}{\scriptsize$\pm$0.3} & \textbf{79.8}{\scriptsize$\pm$0.3} & \textbf{53.6}{\scriptsize$\pm$8.1} & \textbf{60.9}{\scriptsize$\pm$3.0} \\
\midrule
W$_{80}$         & GRAPE-M+A  & 2.18{\scriptsize$\pm$0.02} & 0.379{\scriptsize$\pm$0.003} & 1.47{\scriptsize$\pm$0.16} & 1.63{\scriptsize$\pm$0.07} \\
                 & Ours       & \textbf{1.98}{\scriptsize$\pm$0.02} & \textbf{0.359}{\scriptsize$\pm$0.005} & \textbf{1.34}{\scriptsize$\pm$0.20} & \textbf{1.48}{\scriptsize$\pm$0.07} \\
\bottomrule
\end{tabular}
\end{table}

% \begin{figure}[t]
% \centering
% \def\unitsfig{figures/heating_units_trace.pdf} % <-- path to the image
% \IfFileExists{\unitsfig}{%
%   \includegraphics[width=\columnwidth]{\unitsfig}%
% }{%
%   \fbox{\parbox[c][5cm][c]{0.95\columnwidth}{\centering DaISy heating unit-aware vs unit-unaware trace (image placeholder)}}%
% }
% \caption{Zero-shot estimates of the measured temperature of the DaISy
% heating system, which keeps one reading in 21, by the unit-aware
% estimator (top) and the unit-unaware one (bottom). Each panel shows the
% recorded value (grey), the readings the estimator receives (black dots),
% persistence (dashed), and the median estimate at every step with its
% 80\% interval (shaded).}
% \label{fig:units-trace}
% \end{figure}

\clearpage
\section{Conclusions}
We proposed to treat causal state estimation as an explicit intermediate
task for \ac{imts}: at every event time, estimate the current sensor state of
every channel from the reports measured and received by that time, and
express the uncertainty of each estimate as quantiles. Our estimator
embeds each report by its value, summarizes each channel's recent
reports together with their ages, and lets the channels exchange
information through attention, without resampling the readings to a
grid. It is pre-trained once, on simulated controlled and autonomous
dynamical systems, and applied to new systems without further training.

Applied zero-shot to four public benchmark systems whose channels are
thinned at their own bandwidth, the estimator attained a lower squared
error than persistence, and a lower squared error and \ac{crps} than
\acp{tsfm} orders of magnitude larger, on every system, although the
\acp{tsfm} read the same reports. Its estimates also serve downstream
models.

Filling the missing history of a zero-shot \ac{tsfm} with them improved
the probabilistic forecasts of four models on most systems, without
retraining them. A small read-out trained on the frozen estimator
forecast more accurately than every zero-shot \ac{tsfm} on three of the
four systems and than ASTGI on every plant where it was run, although
Hi-Patch, trained in full, remained more accurate on two plants.
Together, these results indicate that pre-training on simulated physical
systems, with causal state estimation as the only objective, yields
representations that transfer to unseen physical systems and downstream
forecasting.
\section{Future Work}
Several directions follow from these results.
\begin{itemize}[leftmargin=*, itemsep=0.2em]
    \item \textbf{Online downstream tasks.} Using the estimated state and
    its uncertainty as the input of soft sensing, fault detection and
    control, which may use only past reports; PRONTO, for instance, was
    recorded with induced faults for this purpose.
    \item \textbf{Deeper integration with \acp{tsfm}.} Adapting
    \acp{tsfm} to read the estimator's quantiles directly, rather than
    through one filled history per quantile level.
    \item \textbf{A foundation model for \ac{imts}.} Many general-purpose
    \acp{tsfm} expect a regular grid and handle missing values only by
    masking or interpolation. A natural next step is to scale our
    estimator, its pre-training corpus and its read-outs into a
    foundation model dedicated to \ac{imts}: one that reads every report
    at its own time, estimates the current state causally, and serves
    forecasting, imputation and soft sensing from a single pre-trained
    representation, adapting with few examples when some data of the
    target system is available.
\end{itemize}

\bibliographystyle{unsrt}
\bibliography{references}

@inproceedings{rubanova2019latent,
  author    = {Rubanova, Yulia and Chen, Ricky T. Q. and Duvenaud, David K.},
  title     = {Latent Ordinary Differential Equations for Irregularly-Sampled Time Series},
  booktitle = {Advances in Neural Information Processing Systems},
  volume    = {32},
  year      = {2019}
}

@inproceedings{shukla2021multi,
  author    = {Shukla, Satya Narayan and Marlin, Benjamin M.},
  title     = {Multi-Time Attention Networks for Irregularly Sampled Time Series},
  booktitle = {International Conference on Learning Representations},
  year      = {2021}
}

@inproceedings{zhang2024irregular,
  author    = {Zhang, W. and Yin, C. and Liu, H. and Zhou, X. and Xiong, H.},
  title     = {Irregular Multivariate Time Series Forecasting: A Transformable Patching Graph Neural Networks Approach},
  booktitle = {Proceedings of the 41st International Conference on Machine Learning},
  series    = {Proceedings of Machine Learning Research},
  volume    = {235},
  pages     = {60179--60196},
  year      = {2024}
}

@book{franklin2019feedback,
  author    = {Franklin, Gene F. and Powell, J. David and Emami-Naeini, Abbas},
  title     = {Feedback Control of Dynamic Systems},
  edition   = {8th},
  publisher = {Pearson},
  year      = {2019}
}

@incollection{brunton2019linear,
  author    = {Brunton, Steven L. and Kutz, J. Nathan},
  title     = {Linear Control Theory},
  booktitle = {Data-Driven Science and Engineering: Machine Learning, Dynamical Systems, and Control},
  publisher = {Cambridge University Press},
  pages     = {276--320},
  year      = {2019},
  doi       = {10.1017/9781108380690.009}
}

@article{barto1983neuronlike,
  author  = {Barto, Andrew G. and Sutton, Richard S. and Anderson, Charles W.},
  title   = {Neuronlike Adaptive Elements That Can Solve Difficult Learning Control Problems},
  journal = {IEEE Transactions on Systems, Man, and Cybernetics},
  volume  = {SMC-13},
  number  = {5},
  pages   = {834--846},
  year    = {1983}
}

@book{henson1997nonlinear,
  editor    = {Henson, Michael A. and Seborg, Dale E.},
  title     = {Nonlinear Process Control},
  publisher = {Prentice Hall},
  year      = {1997}
}

@article{rowen1983simplified,
  author  = {Rowen, W. I.},
  title   = {Simplified Mathematical Representations of Heavy-Duty Gas Turbines},
  journal = {Journal of Engineering for Power},
  volume  = {105},
  number  = {4},
  pages   = {865--869},
  year    = {1983}
}

@article{vanderpol1926relaxation,
  author  = {van der Pol, Balthasar},
  title   = {On ``Relaxation-Oscillations''},
  journal = {The London, Edinburgh, and Dublin Philosophical Magazine and Journal of Science},
  volume  = {2},
  number  = {11},
  pages   = {978--992},
  year    = {1926}
}

@book{duffing1918erzwungene,
  author    = {Duffing, Georg},
  title     = {Erzwungene Schwingungen bei ver{\"a}nderlicher Eigenfrequenz und ihre technische Bedeutung},
  publisher = {Vieweg},
  year      = {1918}
}

@inproceedings{kuramoto1975self,
  author    = {Kuramoto, Yoshiki},
  title     = {Self-Entrainment of a Population of Coupled Non-Linear Oscillators},
  booktitle = {International Symposium on Mathematical Problems in Theoretical Physics},
  series    = {Lecture Notes in Physics},
  volume    = {39},
  pages     = {420--422},
  publisher = {Springer},
  year      = {1975}
}

@article{erdos1959random,
  author  = {Erd{\H{o}}s, Paul and R{\'e}nyi, Alfr{\'e}d},
  title   = {On Random Graphs {I}},
  journal = {Publicationes Mathematicae Debrecen},
  volume  = {6},
  pages   = {290--297},
  year    = {1959}
}

@inproceedings{lorenz1996predictability,
  author    = {Lorenz, Edward N.},
  title     = {Predictability: A Problem Partly Solved},
  booktitle = {Proceedings of the Seminar on Predictability},
  volume    = {1},
  publisher = {ECMWF},
  year      = {1996}
}

@inproceedings{gilpin2021chaos,
  author    = {Gilpin, William},
  title     = {Chaos as an Interpretable Benchmark for Forecasting and Data-Driven Modelling},
  booktitle = {Proceedings of the Neural Information Processing Systems Track on Datasets and Benchmarks},
  volume    = {1},
  year      = {2021}
}

@book{lotka1925elements,
  author    = {Lotka, Alfred J.},
  title     = {Elements of Physical Biology},
  publisher = {Williams \& Wilkins},
  year      = {1925}
}

@article{volterra1926fluctuations,
  author  = {Volterra, Vito},
  title   = {Fluctuations in the Abundance of a Species Considered Mathematically},
  journal = {Nature},
  volume  = {118},
  pages   = {558--560},
  year    = {1926}
}

@article{burgers1948mathematical,
  author  = {Burgers, J. M.},
  title   = {A Mathematical Model Illustrating the Theory of Turbulence},
  journal = {Advances in Applied Mechanics},
  volume  = {1},
  pages   = {171--199},
  year    = {1948}
}

@article{kuramoto1978diffusion,
  author  = {Kuramoto, Yoshiki},
  title   = {Diffusion-Induced Chaos in Reaction Systems},
  journal = {Progress of Theoretical Physics Supplement},
  volume  = {64},
  pages   = {346--367},
  year    = {1978}
}

@article{sivashinsky1977nonlinear,
  author  = {Sivashinsky, G. I.},
  title   = {Nonlinear Analysis of Hydrodynamic Instability in Laminar Flames {I}. Derivation of Basic Equations},
  journal = {Acta Astronautica},
  volume  = {4},
  number  = {11--12},
  pages   = {1177--1206},
  year    = {1977}
}

@article{citrin2024torax,
  author  = {Citrin, Jonathan and Goodfellow, Ian and Raju, Akhil and Chen, Jeremy and Degrave, Jonas and Donner, Craig and Felici, Federico and Hamel, Philippe and Huber, Andrea and Nikulin, Dmitry and Pfau, David and Tracey, Brendan and Riedmiller, Martin and Kohli, Pushmeet},
  title   = {{TORAX}: A Fast and Differentiable Tokamak Transport Simulator in {JAX}},
  journal = {arXiv preprint arXiv:2406.06718},
  year    = {2024}
}

@article{petzold1983automatic,
  author  = {Petzold, Linda},
  title   = {Automatic Selection of Methods for Solving Stiff and Nonstiff Systems of Ordinary Differential Equations},
  journal = {SIAM Journal on Scientific and Statistical Computing},
  volume  = {4},
  number  = {1},
  pages   = {136--148},
  year    = {1983}
}

@article{kazemi2019time2vec,
  author  = {Kazemi, Seyed Mehran and Goel, Rishab and Eghbali, Sepehr and Ramanan, Janahan and Sahota, Jaspreet and Thakur, Sanjay and Wu, Stella and Smyth, Cathal and Poupart, Pascal and Brubaker, Marcus},
  title   = {Time2Vec: Learning a Vector Representation of Time},
  journal = {arXiv preprint arXiv:1907.05321},
  year    = {2019}
}

@article{gneiting2007strictly,
  author  = {Gneiting, Tilmann and Raftery, Adrian E.},
  title   = {Strictly Proper Scoring Rules, Prediction, and Estimation},
  journal = {Journal of the American Statistical Association},
  volume  = {102},
  number  = {477},
  pages   = {359--378},
  year    = {2007},
  doi     = {10.1198/016214506000001437}
}

@inproceedings{
luo2025hipatch,
title={Hi-Patch: Hierarchical Patch {GNN} for Irregular Multivariate Time Series},
author={Yicheng Luo and Bowen Zhang and Zhen Liu and Qianli Ma},
booktitle={Forty-second International Conference on Machine Learning},
year={2025},
url={https://openreview.net/forum?id=nBgQ66iEUu}
}

@misc{liu2026astgiadaptivespatiotemporalgraph,
      title={ASTGI: Adaptive Spatio-Temporal Graph Interactions for Irregular Multivariate Time Series Forecasting}, 
      author={Xvyuan Liu and Xiangfei Qiu and Hanyin Cheng and Xingjian Wu and Chenjuan Guo and Bin Yang and Jilin Hu},
      year={2026},
      eprint={2509.23313},
      archivePrefix={arXiv},
      primaryClass={cs.LG},
      url={https://arxiv.org/abs/2509.23313}, 
}

@inproceedings{vaswani2017attention,
  author    = {Vaswani, Ashish and Shazeer, Noam and Parmar, Niki and Uszkoreit, Jakob and Jones, Llion and Gomez, Aidan N. and Kaiser, Łukasz and Polosukhin, Illia},
  title     = {Attention is All you Need},
  booktitle = {Advances in Neural Information Processing Systems (NIPS)},
  pages     = {5998--6008},
  year      = {2017},
  url       = {http://arxiv.org/abs/1706.03762}
}

@misc{lee2019settransformerframeworkattentionbased,
      title={Set Transformer: A Framework for Attention-based Permutation-Invariant Neural Networks}, 
      author={Juho Lee and Yoonho Lee and Jungtaek Kim and Adam R. Kosiorek and Seungjin Choi and Yee Whye Teh},
      year={2019},
      eprint={1810.00825},
      archivePrefix={arXiv},
      primaryClass={cs.LG},
      url={https://arxiv.org/abs/1810.00825}, 
}

@book{butcher2016numerical,
  author    = {Butcher, John C.},
  title     = {Numerical Methods for Ordinary Differential Equations},
  edition   = {3},
  publisher = {John Wiley \& Sons},
  address   = {Chichester, UK},
  year      = {2016},
  doi       = {10.1002/9781119121534}
}

@misc{petralia2026timestral,
      title={Timestral}, 
      author={Adrien Petralia and others},
      year={2026},
      eprint={2610.37585},
      archivePrefix={arXiv},
      primaryClass={cs.AI},
      url={https://arxiv.org/abs/2610.37585}, 
}

@inproceedings{wigren2013three,
  author    = {Wigren, Torbj{\"o}rn and Schoukens, Johan},
  title     = {Three free data sets for development and benchmarking in
               nonlinear system identification},
  booktitle = {Proceedings of the European Control Conference (ECC)},
  pages     = {2933--2938},
  year      = {2013}
}

@article{stief2019heterogeneous,
  author  = {Stief, Anna and Tan, Ruomu and Cao, Yi and Ottewill, James R.
             and Thornhill, Nina F. and Baranowski, Jerzy},
  title   = {A heterogeneous benchmark dataset for data analytics:
             Multiphase flow facility case study},
  journal = {Journal of Process Control},
  volume  = {79},
  pages   = {41--55},
  year    = {2019}
}

@article{demoor1997daisy,
  author  = {De Moor, Bart and De Gersem, Peter and De Schutter, Bart and
             Favoreel, Wouter},
  title   = {{DAISY}: A database for identification of systems},
  journal = {Journal A},
  volume  = {38},
  number  = {3},
  pages   = {4--5},
  year    = {1997}
}

@misc{ansari2025chronos2univariateuniversalforecasting,
      title={Chronos-2: From Univariate to Universal Forecasting}, 
      author={Abdul Fatir Ansari and Oleksandr Shchur and Jaris Küken and Andreas Auer and Boran Han and Pedro Mercado and Syama Sundar Rangapuram and Huibin Shen and Lorenzo Stella and Xiyuan Zhang and Mononito Goswami and Shubham Kapoor and Danielle C. Maddix and Pablo Guerron and Tony Hu and Junming Yin and Nick Erickson and Prateek Mutalik Desai and Hao Wang and Huzefa Rangwala and George Karypis and Yuyang Wang and Michael Bohlke-Schneider},
      year={2025},
      eprint={2510.15821},
      archivePrefix={arXiv},
      primaryClass={cs.LG},
      url={https://arxiv.org/abs/2510.15821}, 
}

@misc{timesfm3,
  author       = {{Google Research}},
  title        = {{TimesFM}~3: A Zero-Shot Foundation Model for Multivariate
                  Forecasting},
  year         = {2026},
  howpublished = {\url{https://research.google/blog/timesfm-3-a-zero-shot-foundation-model-for-multivariate-forecasting/}}
}

@misc{toto2,
      title={Toto 2.0: Time Series Forecasting Enters the Scaling Era}, 
      author={Emaad Khwaja and Chris Lettieri and Gerald Woo and Eden Belouadah and Marc Cenac and Guillaume Jarry and Enguerrand Paquin and Xunyi Zhao and Viktoriya Zhukov and Othmane Abou-Amal and Chenghao Liu and Ameet Talwalkar and David Asker},
      year={2026},
      eprint={2605.20119},
      archivePrefix={arXiv},
      primaryClass={cs.LG},
      url={https://arxiv.org/abs/2605.20119}, 
}

@misc{zhang2026grouprepresentationalpositionencoding,
      title={Group Representational Position Encoding}, 
      author={Yifan Zhang and Zixiang Chen and Yifeng Liu and Zhen Qin and Huizhuo Yuan and Kangping Xu and Yang Yuan and Quanquan Gu and Andrew Chi-Chih Yao},
      year={2026},
      eprint={2512.07805},
      archivePrefix={arXiv},
      primaryClass={cs.LG},
      url={https://arxiv.org/abs/2512.07805}, 
}

@misc{su2023roformerenhancedtransformerrotary,
      title={RoFormer: Enhanced Transformer with Rotary Position Embedding}, 
      author={Jianlin Su and Yu Lu and Shengfeng Pan and Ahmed Murtadha and Bo Wen and Yunfeng Liu},
      year={2023},
      eprint={2104.09864},
      archivePrefix={arXiv},
      primaryClass={cs.CL},
      url={https://arxiv.org/abs/2104.09864}, 
}

@InProceedings{li2026normuon,
  title = 	 {{N}or{M}uon: Making Muon more efficient and scalable},
  author =       {Li, Zichong and Liu, Liming and Liang, Chen and Chen, Weizhu and Zhao, Tuo},
  booktitle = 	 {Proceedings of the 43rd International Conference on Machine Learning},
  pages = 	 {68514--68533},
  year = 	 {2026},
  editor = 	 {Zhang, Tong and Dudik, Miroslav and Jaggi, Martin and Agarwal, Alekh and Li, Sharon and Schuurmans, Dale and Zhu, Jerry and Berkenkamp, Felix and Dong, Hanze and Bietti, Alberto},
  volume = 	 {306},
  series = 	 {Proceedings of Machine Learning Research},
  month = 	 {06--11 Jul},
  publisher =    {PMLR},
  url = 	 {https://proceedings.mlr.press/v306/li26dh.html},
}

@misc{loshchilov2019decoupled,
      title={Decoupled Weight Decay Regularization}, 
      author={Ilya Loshchilov and Frank Hutter},
      year={2019},
      eprint={1711.05101},
      archivePrefix={arXiv},
      primaryClass={cs.LG},
      url={https://arxiv.org/abs/1711.05101}, 
}
\section{Appendix}
\subsection{Training Configuration}
The estimator has width $D=64$ throughout. Each channel's sequence
holds its $L=64$ most recent reports; the per-channel Transformer has
four layers with four heads, the seed query that pools them has four
heads, and one Transformer layer exchanges information across channels.
The age encoding has 16 Time2Vec features and four span features
(Eq.~\eqref{eq:age}), and the quantile head outputs $K=21$ quantiles.

We pre-train with NorMuon~\cite{li2026normuon} at a learning rate of
$10^{-3}$ for the weight matrices of the value embedding and the
estimator, and with AdamW~\cite{loshchilov2019decoupled} at $10^{-4}$
for the remaining parameters, including the quantile head, without
weight decay. The set of active training episodes varies across training stages. Each step reads a batch of 64 examples, and training runs
for 50 epochs of 5{,}000 steps, 250{,}000 steps in all, with the
learning rate decayed to zero along a cosine schedule. Gradients are
clipped to a norm of 1, and training runs in 32-bit floating point. We
use the weights at the end of training.
\end{document}